\documentclass[10pt,twocolumn,letterpaper]{article}
\usepackage[pagenumbers]{cvpr}

\usepackage{multirow}
\usepackage{float}
\definecolor{cvprblue}{rgb}{0.21,0.49,0.74}
\usepackage[breaklinks,colorlinks,allcolors=cvprblue]{hyperref}

\newcommand{\SeaRaVTitle}{SeaRaV: A Maritime Radar--Vision Benchmark and a Radar-Centric Fusion Framework for Vessel Detection}
\newcommand{\SeaRaVAuthors}{Kun Zuo, Shihong Liu, Ziao Li, Tingxuan Gu, Chenqiang Gao}
\title{\SeaRaVTitle}
\author{\SeaRaVAuthors\\
School of Intelligent Systems Engineering, Sun Yat-sen University}
\hypersetup{pdftitle={\SeaRaVTitle},pdfauthor={\SeaRaVAuthors}}

\begin{document}
\maketitle
\begin{abstract}
Maritime radar–vision object detection combines marine navigation radar and visual cameras for wide-area perception.
However, large-scale datasets with explicit object-level correspondences remain scarce.
Joint vessel detection and association across heterogeneous modalities and views also remain challenging.
To address these issues, this paper introduces SeaRaV, a maritime radar–vision benchmark, and proposes a geometry-guided radar-centric fusion framework.
SeaRaV provides 22,744 unique synchronized samples collected in simulation and 151,854 object-level radar–vision correspondences.
It covers diverse maritime scenes and observation conditions, with vessels at varying distances and scales.
The framework initializes shared queries from radar observations and uses radar–camera geometry to integrate corresponding visual features.
Paired annotations jointly supervise each shared query to predict corresponding vessel boxes in both modalities.
Comprehensive experiments on SeaRaV and real-world datasets demonstrate the value of the benchmark and the effectiveness of the proposed framework.
The dataset, code, and model weights are available via \href{https://github.com/ziskazuo/SeaRaV}{https://github.com/ziskazuo/SeaRaV}.
\end{abstract}

\begin{figure}[t!]
\centering
\includegraphics[width=\linewidth]{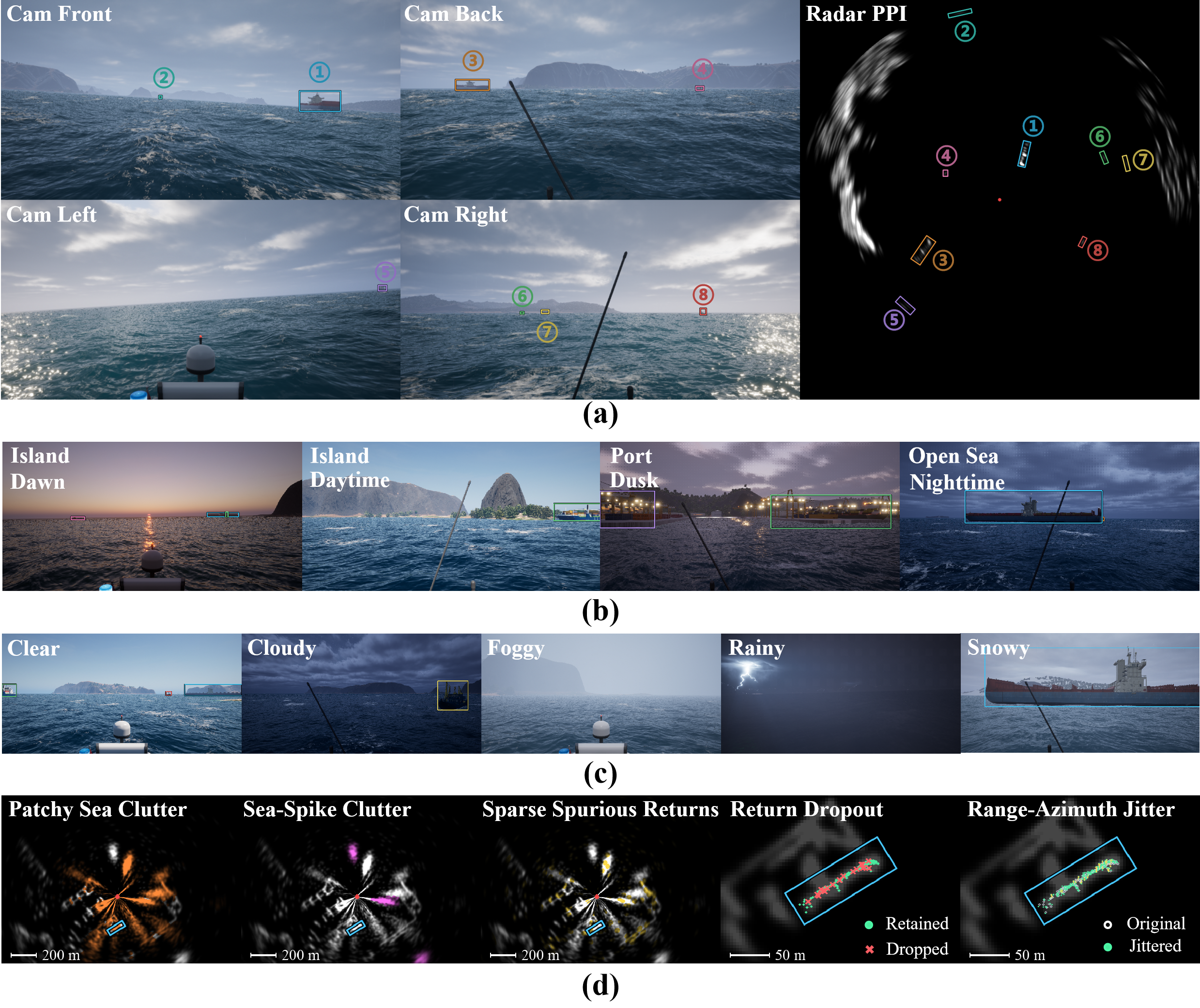}
\caption{Overview of SeaRaV. (a) A synchronized radar–vision sample. Matching colors and IDs identify the same vessel across modalities and camera views. (b) Maritime scenes and times of day. (c) Weather conditions. (d) Simulated radar degradation visualized in PPI images.}
\label{fig:dataset_overview}
\end{figure}

\section{Introduction}
\label{sec:introduction}
Marine navigation radar provides range and bearing measurements and serves as a primary sensor for wide-area maritime perception. Cameras complement radar measurements with object appearance. Radar–vision fusion supports situational awareness for autonomous navigation~\cite{yao2025usvtrack} and collision avoidance~\cite{jeong2024activeavoidance}.

Despite its importance, existing datasets do not yet adequately support large-scale joint learning and evaluation of maritime radar–vision object detection. Sea clutter, multipath, and overlapping radar echoes complicate radar target annotation, contributing to the scarcity of datasets with explicit object-level radar–vision correspondences~\cite{defilippo2021robowhaler,jang2026moana,huang2025whutmsfvessel,xu2025mmships,chung2023pohang}. Object-level correspondences can explicitly tie radar and visual supervision to the same object, helping models learn shared representations for joint vessel detection and association. The scarcity of these annotations limits such learning and hinders the evaluation of cross-modal association. Moreover, some datasets release only part of the collected data~\cite{huang2025whutmsfvessel}, and existing paired annotations cover only a subset of vessels~\cite{choi2025polaris}, further limiting the scale of paired samples. Overall, existing datasets remain limited in three respects: object-level cross-modal correspondences, the scale of publicly available paired data, and annotation completeness. Therefore, a large-scale, diverse marine radar–vision dataset with explicit object-level correspondences and exhaustive vessel annotations is needed.

\begin{table*}[t]
\caption{Comparison of representative maritime radar\textendash{}vision datasets.}
\label{tab:maritime_datasets}
\centering
\begingroup
\footnotesize
\setlength{\tabcolsep}{3pt}
\renewcommand{\arraystretch}{1.4}
\begin{tabular*}{\textwidth}{@{\extracolsep{\fill}}lccccccc@{}}
\toprule
\textbf{Dataset} & \textbf{Type} & \textbf{Scene} & \textbf{Platform} &
\begin{tabular}[c]{@{}c@{}}\textbf{Vision}\\\textbf{annotations}\end{tabular} &
\begin{tabular}[c]{@{}c@{}}\textbf{Radar}\\\textbf{annotations}\end{tabular} &
\begin{tabular}[c]{@{}c@{}}\textbf{Object-level}\\\textbf{correspondences}\end{tabular} &
\begin{tabular}[c]{@{}c@{}}\textbf{Object-level}\\\textbf{paired samples}\end{tabular} \\
\midrule
MIT Sea~\cite{defilippo2021robowhaler} & Real & Inland waterways, ports & Shipborne & $\times$ & $\times$ & $\times$ & 0 \\
PoLaRIS~\cite{choi2025polaris} & Real & Inland waterways, ports & Shipborne & $\checkmark$ & $\triangle$ & $\triangle$ & 295 \\
MOANA~\cite{jang2026moana} & Real & Islands, ports & Shipborne & $\triangle$ & $\triangle$ & $\times$ & 0 \\
WHUT-MSFVessel~\cite{huang2025whutmsfvessel} & Real & Inland waterways & Shore-based & $\checkmark$ & $\triangle$ & $\times$ & 0 \\
MMShips~\cite{xu2025mmships} & Real & Inland waterways & Shore-based & $\checkmark$ & $\times$ & $\times$ & 0 \\
\midrule
\textbf{SeaRaV} & \textbf{Synthetic} & \textbf{Islands, ports, open sea} & \textbf{Shipborne} & \textbf{$\checkmark$} & \textbf{$\checkmark$} & \textbf{$\checkmark$} & \textbf{22,744} \\
\bottomrule
\end{tabular*}

\vspace{2pt}
\begin{minipage}{\textwidth}
\footnotesize
\setlength{\parindent}{0pt}
\setlength{\parskip}{1pt}
\textbf{Note:} $\checkmark$ indicates complete coverage, $\triangle$ indicates coverage limited to a subset of samples or vessels, and $\times$ indicates no available annotations or correspondences.
\par
\end{minipage}
\endgroup
\end{table*}

Beyond dataset limitations, radar-centric fusion remains underexplored for wide-area vessel detection. Existing maritime methods~\cite{xu2025multistage,xu2025mmships} project radar-derived target locations onto visible images to assist vessel detection. Radar-centric detection instead uses a common radar coordinate frame to organize vessel candidates and integrate corresponding visual observations. Plan-position indicator (PPI) images retain the range–bearing organization, making them a natural basis for wide-area vessel detection. Related studies have explored radar-centric fusion for autonomous driving~\cite{leitgeb2026dinorade} and point-cloud fusion for water-surface object detection~\cite{song2025ravideep}. These methods, however, are designed for short-range perception using millimeter-wave radar. In wide-area maritime scenes, vessels are observed at greater distances and across a broad range of bearings, with more pronounced range-dependent variations in both radar and visual observations. These conditions demand that models reliably associate radar-space vessel hypotheses with corresponding visual evidence, enabling object-level fusion for joint detection.

To address these challenges, we introduce SeaRaV, a large-scale marine radar–vision dataset, and a geometry-guided radar-centric multimodal vessel detection framework. SeaRaV provides 22,744 unique synchronized samples and 151,854 object-level radar–vision correspondences. Simulator-provided vessel identities and states enable consistent object-level annotations and correspondences across both modalities. Fig.~\ref{fig:dataset_overview} illustrates SeaRaV's paired radar–vision observations of vessels at varying distances and scales across diverse maritime scenes, times of day, and weather conditions. SeaRaV also incorporates multiple forms of radar noise and observation degradation, supporting radar–vision detection research under varying observation conditions. Each radar-initialized shared query uses radar–camera geometry to retrieve and fuse corresponding visual features, then predicts corresponding vessel boxes in PPI and visible images under object-level paired supervision. Experiments on SeaRaV and real-world data demonstrate the benchmark's utility and the framework's effectiveness for joint vessel detection and association, particularly at long ranges and under radar degradation. The complete SeaRaV dataset, code, and weights will be made publicly available.

The main contributions of this paper are summarized as follows:
\begin{itemize}
\item We introduce SeaRaV. To the best of our knowledge, it is the first large-scale marine radar–vision benchmark to provide exhaustive object-level paired annotations for wide-area vessel detection.
\item We propose a geometry-guided radar-centric fusion framework that couples vessel detection and cross-modal association through radar-initialized shared queries. Each query integrates visual features and predicts corresponding vessel boxes in PPI and visible images under object-level paired supervision.
\end{itemize}

\section{Related Work}
\label{sec:related_work}

\subsection{Maritime Radar--Vision Datasets}
Recently, several maritime radar–vision datasets have been released. MIT Sea~\cite{defilippo2021robowhaler} provides unannotated sensor data from inland waterways and ports. PoLaRIS~\cite{choi2025polaris} extends Pohang Canal~\cite{chung2023pohang} with detection and tracking annotations, including object-level radar–vision correspondences covering only part of the sequences and a subset of vessels within a scene. MOANA~\cite{jang2026moana} provides X- and W-band radar data at different detection ranges, with radar and vision annotations for only a subset but no object-level correspondences. WHUT-MSFVessel~\cite{huang2025whutmsfvessel} provides shore-based waterway observations under varying vessel traffic densities, with radar and vision annotations but no object-level correspondences. Only part of the collected data is publicly available. MMShips~\cite{xu2025mmships} provides visible images aligned with radar-guided region-of-interest masks. As summarized in Table~\ref{tab:maritime_datasets}, available paired radar–vision annotations are limited in scale and vessel coverage. SeaRaV complements existing real-world datasets with large-scale simulated data and exhaustive object-level paired annotations, supporting joint learning and evaluation of vessel detection and association.

\subsection{Radar--Vision Multimodal Object Detection}
In autonomous driving, RCBEVDet~\cite{lin2024rcbevdet} aligns radar and visual features in a shared bird's-eye-view (BEV) space. RaCFormer~\cite{chu2025racformer} initializes object queries using a distance-aware circular layout and aggregates features from BEV and camera views. DinoRADE~\cite{leitgeb2026dinorade} constructs spatial queries from dense radar spectra and retrieves corresponding visual features through geometric projection. For water-surface perception, Achelous++~\cite{guan2026achelouspp} and ASY-VRNet~\cite{guan2024asyvrnet} project 4D millimeter-wave radar observations onto visible images, using gated adaptive fusion and asymmetric feature interaction, respectively. RaViDeep~\cite{song2025ravideep} fuses radar points with pseudo-point clouds generated from radar-guided depth estimates. For marine radar, Multistage Fusion~\cite{xu2025multistage} guides visual query generation with projected radar clusters and obtains vessel ranges through post-detection association. MM-ShipNet~\cite{xu2025mmships} fuses mask features derived from radar positions and AIS vessel dimensions with visual features and selects detection queries from the fused representation. Overall, existing methods have explored spatial-prior guidance and cross-modal feature fusion. However, radar-centric frameworks that couple vessel detection with cross-modal correspondence through explicit object-level paired supervision remain underexplored in wide-area maritime settings.

\section{SeaRaV Dataset}
\label{sec:dataset}
Obtaining reliable object-level radar–vision correspondences from real maritime data remains challenging. In contrast, simulation provides synchronized observations and enables point-level annotations. To leverage these capabilities, we collect data using MMUSV-Sim~\cite{li2026mmusvsim}, a maritime simulation platform built on Unreal Engine 5 and Microsoft's Project AirSim. SeaRaV is designed around three key goals: diverse synchronized maritime observations, controlled radar noise and observation degradation, and reliable object-level paired annotations.

\subsection{Data Acquisition}
\label{sec:data_acquisition}
We construct three representative maritime scenes: coastal waters around islands, ports, and the open sea. The scenes feature 22 vessel models with different appearances and sizes, including cargo ships, fishing vessels, recreational boats, and passenger ships. Data are collected at dawn, during the day, at dusk, and at night under clear, cloudy, foggy, rainy, and snowy conditions. Simulated time advances continuously during collection.

One simulated radar and four cameras are mounted on the data-collection vessel at a height of $6~\mathrm{m}$. The radar–camera calibration needed for geometric projection is included in the dataset. The radar uses ray-based sampling, casting rays at fixed angular intervals and recording the nearest valid scene intersection. Similar ray-based approaches to radar simulation have been used in RadSimReal~\cite{bialer2024radsimreal} and RadaRays~\cite{mock2025radarays}. The radar covers $360^{\circ}$ horizontally and $-15^{\circ}$ to $+15^{\circ}$ vertically, with $0.5^{\circ}$ angular sampling in both directions and a maximum range of $2000~\mathrm{m}$. The four cameras face forward, backward, left, and right, each with a resolution of $1024\times512$ and a $90^{\circ}$ horizontal field of view, providing $360^{\circ}$ horizontal coverage. We vary vessel trajectories to capture different relative positions and orientations. Radar point clouds, four visible images, and vessel states are recorded synchronously at $1~\mathrm{Hz}$. The state records include vessel IDs, poses, dimensions, and 3D bounding boxes. No simulated noise or random perturbations are added to the original radar point clouds. We then generate noise-degraded variants and convert both the original and degraded point clouds into PPI images.

\subsection{Radar Degradation Simulation}
\label{sec:radar_noise_simulation}
Real marine radar observations include patchy sea clutter from sea-surface scattering, sea-spike clutter from breaking waves~\cite{watts2022challenges}, and sparse spurious returns from environmental and system noise~\cite{mock2025radarays}. Echo fluctuations and sea clutter can cause weak returns to be missed~\cite{lisowski2022quality}, while range and bearing errors introduce positional jitter~\cite{vivone2017converted}. SeaRaV simulates these five observation-level degradations by modifying each original radar point cloud $\mathcal P_0$, with the resulting PPI visualizations shown in Fig.~\ref{fig:dataset_overview}(d).

Sea clutter is spatially nonuniform, with return strength varying across range and viewing direction. We generate $K$ local patches in range and azimuth. Patch-center ranges are biased toward shorter distances. Azimuths are sampled from a directionally biased distribution. Each patch weight is the product of a unit-mean Gamma texture variable, an exponential random variable, and an exponentially decaying range envelope. After normalization, these weights define a multinomial distribution that allocates $N_c$ clutter points across patches. The resulting patchy sea clutter point cloud $\mathcal C$ is
\begin{equation}
\mathcal C=
\biguplus_{k=1}^{K}
\left\{\Phi(\boldsymbol\mu_k+\boldsymbol\epsilon_{kj},z_{kj})\right\}_{j=1}^{n_k},
\label{eq:patchy_sea_clutter}
\end{equation}
where $\uplus$ denotes point-cloud concatenation; $\Phi$ clips the sampled horizontal ranges to $[20,2000]~\mathrm{m}$ and converts the points to 3D Cartesian coordinates; $\boldsymbol\mu_k$ is the center of the $k$th patch in range and azimuth; $\boldsymbol\epsilon_{kj}$ contains independent zero-mean Gaussian perturbations in range and azimuth for patch $k$, point $j$, with standard deviations controlling the local patch size; $z_{kj}$ is a height sampled from a Gaussian distribution near the sea surface; $n_k$ is the number of points assigned to patch $k$, with a total of $N_c$ points across all patches.

Sea spikes are localized, unusually strong sea-clutter returns that can resemble small targets. We model sea-spike clutter with a few point clusters whose total point count is a specified fraction of $N_c$. A multinomial distribution assigns the points to the clusters with equal probabilities, without the random texture weights or range envelope used for patchy sea clutter. Cluster-center ranges are sampled from preset intervals with prescribed probabilities. Their azimuths are uniform, without the directional bias used for patchy sea clutter. Around each center, we independently sample range and azimuth from Gaussian distributions using prescribed standard deviations. Height sampling, range clipping, and Cartesian conversion follow Eq.~\eqref{eq:patchy_sea_clutter}. The cluster points are concatenated to form the sea-spike point cloud $\mathcal S$.

Radar observations may contain isolated spurious responses in addition to genuine echoes. We generate a sparse spurious return point cloud $\mathcal F$ with a point count proportional to the number of original radar points. For each point, we choose a range interval with preset probabilities, sample range uniformly within it, and sample azimuth uniformly over the full azimuth range. Height sampling follows the Gaussian procedure described above. Points are generated independently rather than in local clusters.

Missing returns leave vessel responses sparse or incomplete. To simulate this loss, return dropout $\mathcal D$ independently removes each original radar point with a preset probability that increases with the degradation level.

Range and bearing errors displace radar returns, with a given bearing error causing larger positional offsets at longer ranges. Range–azimuth jitter $\mathcal J$ is applied after return dropout to simulate position variations in retained points. We convert the $N_d$ points in the retained point cloud $\mathcal P_d$ to range, azimuth, and height coordinates, then independently perturb each coordinate using zero-mean Gaussian noise with the corresponding standard deviation. Then, we clip negative ranges to zero and convert the points back to 3D Cartesian coordinates:
\begin{equation}
\mathcal J(\mathcal P_d)=
\left\{
\begin{pmatrix}
[r_i+\delta r_i]_+\cos(\theta_i+\delta\theta_i)\\
[r_i+\delta r_i]_+\sin(\theta_i+\delta\theta_i)\\
z_i+\delta z_i
\end{pmatrix}
\right\}_{i=1}^{N_d},
\label{eq:range_azimuth_jitter}
\end{equation}
where $r_i$, $\theta_i$, and $z_i$ are the horizontal range, azimuth, and height of the $i$th point, respectively; $\delta r_i$, $\delta\theta_i$, and $\delta z_i$ are the corresponding perturbations; $[\cdot]_+$ clips negative values to zero.

For degradation level $\ell$, we combine the five operations to obtain the radar point cloud $\mathcal P_\ell$:
\begin{equation}
\mathcal P_\ell=
\mathcal J_\ell\!\left(\mathcal D_\ell(\mathcal P_0)\right)
\uplus\mathcal C_\ell\uplus\mathcal S_\ell\uplus\mathcal F_\ell.
\label{eq:radar_point_augmentation}
\end{equation}
Informed by visual inspection of real-world radar data, we generate Low, Mid, and High variants with increasing dropout probabilities, perturbation magnitudes, and interference densities. All variants of each synchronized sample share the same visible images and vessel IDs, allowing controlled comparisons across radar degradation levels.

\subsection{Object-Level Paired Annotation}
\label{sec:multimodal_annotation}
\label{sec:radar_ppi_construction}
We first convert original radar point clouds and their noise-degraded variants into PPI images, then generate modality-specific annotations linked by simulator-recorded vessel IDs. We generate radar boxes from valid responses in the original observations and vision boxes from visible vessel regions.

\begin{figure}[t]
\centering
\includegraphics[width=\linewidth]{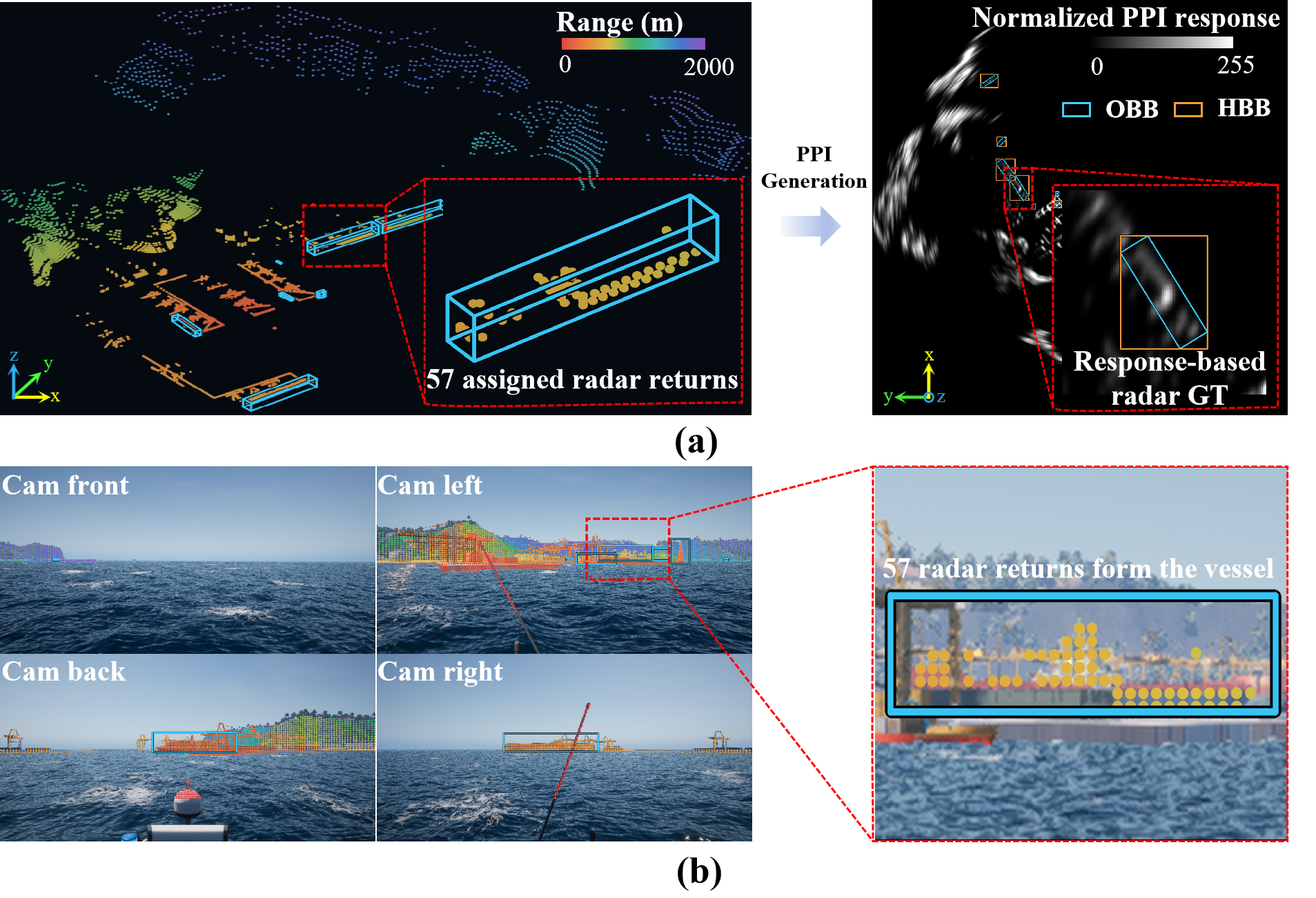}
\caption{Multimodal annotation and geometric correspondence for the same vessel. (a) Assigned radar returns form PPI responses used to generate oriented (cyan) and horizontal (orange) bounding boxes. (b) Correspondence between radar returns and refined vision annotations.}
\label{fig:multimodal_annotation}
\end{figure}

\begin{figure*}[t]
\centering
\includegraphics[width=\textwidth]{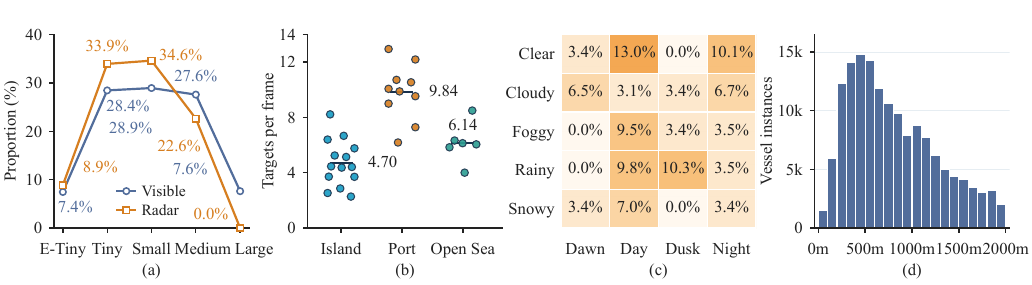}
\caption{Statistics of SeaRaV. (a) Scale distributions of paired vessel bounding boxes after image-area normalization. (b) Per-sequence mean vessel counts per frame (dots) and scene-level averages (horizontal lines). (c) Sample proportions by weather condition and time of day. (d) Distribution of vessel distances in 100 m bins.}
\label{fig:dataset_statistics}
\end{figure*}

We construct a range–azimuth grid with $5~\mathrm{m}$ range and $1^{\circ}$ azimuth intervals and accumulate range-weighted returns per cell:
\begin{equation}
A_\ell(m,n)=
\sum_{\mathbf p_i\in\mathcal P_\ell}
w(\rho_i)\,
\mathbf 1\!\left[(\rho_i,\theta_i)\in\Omega_{mn}\right],
\label{eq:ppi_generation}
\end{equation}
where $A_\ell(m,n)$ is the accumulated response under noise condition $\ell$ in cell $(m,n)$; $\mathcal P_\ell$ is the corresponding radar point cloud; $w(\rho_i)$ is the range weight of the $i$th return, whose slant range is $\rho_i$; $\mathbf 1[\cdot]$ is the indicator function; $\theta_i$ is the return's azimuth; $\Omega_{mn}$ is the region of range–azimuth cell $(m,n)$. After logarithmic response compression and smoothing, scan conversion and normalization produce a Cartesian PPI image.

As shown in Fig.~\ref{fig:multimodal_annotation}(a), each radar return is assigned to at most one vessel whose 3D bounding box contains it. After PPI conversion, we locate each vessel's valid response region using its assigned returns. We fit a minimum-area oriented bounding box (OBB) to this region and save it with its enclosing horizontal bounding box (HBB). We project each vessel's 3D geometry into camera views to obtain candidate box prompts for SAM3~\cite{carion2025sam3}, which segments visible vessel regions in the full images. We derive horizontal bounding boxes from the masks and assign corresponding vessel IDs. The annotations are manually checked and corrected where needed. Fig.~\ref{fig:multimodal_annotation}(b) illustrates the resulting correspondence between radar returns and vision annotations.

\subsection{Dataset Statistics}
\label{sec:dataset_statistics}
SeaRaV contains 22,744 synchronized samples before noise augmentation and 90,976 PPI records across all radar variants. Object-level pairs are counted once per vessel per frame, regardless of radar variants or camera views.
Using the RGBT-Tiny~\cite{ying2025rgbttiny} categories, Fig.~\ref{fig:dataset_statistics}(a) shows that $77.4\%$ of radar annotations and $64.8\%$ of vision annotations are Small or smaller. Such objects are common in wide-area maritime scenes and offer limited detail for detection and localization. Radar boxes are more concentrated in the smaller categories, whereas a higher proportion of vision boxes fall into the Medium and Large categories. SeaRaV's object-level paired annotations support evaluation of joint detection and association across these modality-specific scale distributions. Figure~\ref{fig:dataset_statistics}(b) shows that port scenes have the highest mean vessel count per frame, while sequence-level means vary within and overlap across scene types. SeaRaV's sparse and crowded scenes support robustness testing of vessel detection and cross-modal association. Figure~\ref{fig:dataset_statistics}(c) shows daytime and nighttime observations under each weather condition. Together with controlled radar degradation, this coverage supports evaluating joint vessel detection and association under varying illumination, visibility, and background appearance. Figure~\ref{fig:dataset_statistics}(d) shows SeaRaV's broad range coverage, with $31.6\%$ of radar targets between $1000$ and $2000~\mathrm{m}$. Distant vessels tend to produce sparser radar returns and occupy smaller regions in visible images. Evaluating detection and cross-modal association by distance allows long-range performance to be assessed separately from overall scores.

We divide the 30 acquisition sequences into 20 training, 4 validation, and 6 test sequences. Each split approximately preserves the full dataset's proportions of all three scene types. The training set covers all five weather conditions and four times of day, while separate sequences spanning varied conditions are reserved for validation and testing.

\section{Radar-Centric Fusion Framework}
\label{sec:method}
\begin{figure*}[t]
\centering
\input{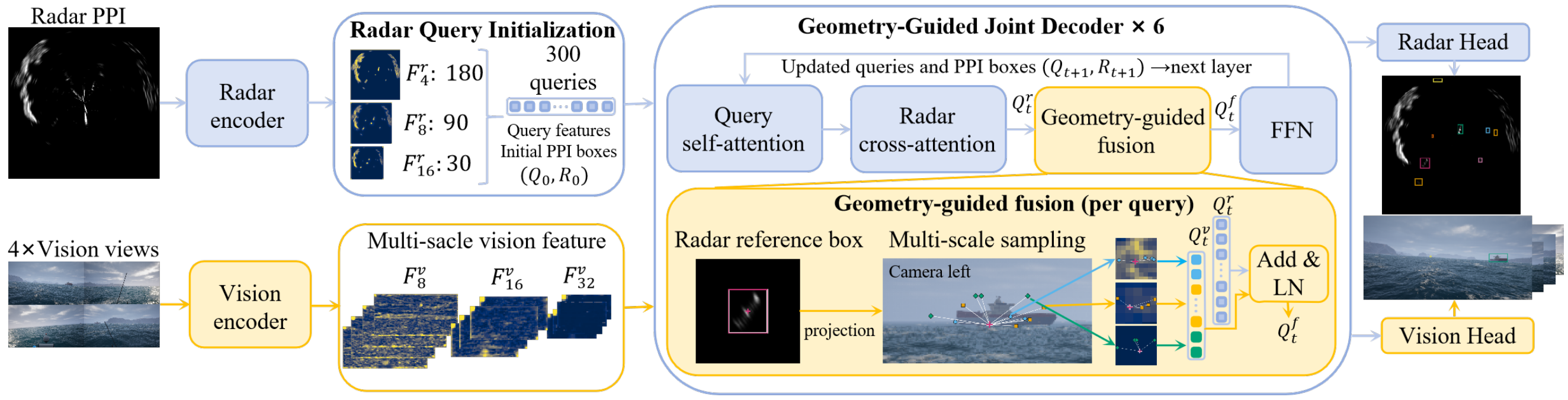}%
\caption{Overview of the proposed geometry-guided radar-centric vessel detection framework.}
\label{fig:method_overview}
\end{figure*}

The framework initializes shared object queries from radar observations and uses known radar–camera geometry to retrieve and fuse corresponding visual information. As shown in Fig.~\ref{fig:method_overview}, it extracts features from a synchronized PPI image and four visible images. Each decoder layer aggregates radar and visual features to update the shared queries. SeaRaV's object-level paired annotations jointly supervise each query to predict corresponding vessel boxes in PPI and visible images. The model uses RT-DETR's encoder–decoder architecture~\cite{zhao2024rtdetr}.

\subsection{Radar Query Initialization}
\label{sec:radar_query_modeling}
Radar queries are initialized from multi-scale radar features. Let $F_s^r$ and $F_s^v$ denote radar and visual features at stride $s$, respectively. We first predict dense proposal scores and PPI reference boxes on $F_4^r$ and preselect proposals by score. We then fuse $F_4^r$ and $F_8^r$ features sampled at each proposal box center with box positional encoding to update proposal scores and reference boxes before selection. We select additional proposals from $F_8^r$ and $F_{16}^r$ and merge them with $F_4^r$ proposals to form $N=300$ initial queries and reference boxes $(Q_0,R_0)$. Here, $Q_0$ denotes the initial query features, and $R_0$ denotes their normalized horizontal bounding boxes in PPI image coordinates.

\subsection{Geometry-Guided Fusion}
\label{sec:geometry_guided_fusion}
As shown in Fig.~\ref{fig:method_overview}, geometry-guided fusion retrieves corresponding visual information using current PPI reference boxes and fuses it into radar queries. Decoding starts from $(Q_0,R_0)$, with $(Q_t,R_t)$ denoting the input at iteration $t$. Each layer uses query self-attention to model proposal relationships, then radar cross-attention to aggregate multi-scale radar features into radar queries $Q_t^r$. The PPI reference box centers are projected into camera views to locate visual reference points. Deformable attention~\cite{zhu2021deformable} aggregates multi-scale visual features sampled around these points, with offsets and weights predicted from radar queries. We add the aggregated visual features $Q_t^v$ to the radar queries $Q_t^r$ and apply layer normalization to obtain fused queries $Q_t^f$. A feed-forward network (FFN) updates the fused queries to $Q_{t+1}$. The PPI reference boxes are also updated, and their centers guide visual retrieval in the next layer.

After decoding, the radar head produces PPI detections from the final shared queries, with box centers projected into each camera as reference points. The vision head combines these points, the shared queries, and corresponding visual features to predict boxes and per-camera visibility. During training, we match PPI predictions to ground-truth vessels for radar detection supervision. For each matched query, we compute the vision loss from the same vessel's vision boxes and per-camera visibility labels using object-level correspondences. Radar classification uses focal loss, while per-camera visibility uses binary cross-entropy. Both modalities use $L_1$ and GIoU box losses, with vision box losses limited to views where the vessel is visible. The same radar detection losses also supervise the proposal stage and intermediate decoder layers.

\section{Experiments}
\label{sec:experiments}
We first benchmark a range of representative methods on SeaRaV, comparing vessel detection and cross-modal association. Ablation studies then examine geometry-guided fusion and object-level paired supervision. Finally, real-world adaptation experiments assess the value of SeaRaV pretraining for radar detection and the effectiveness of the proposed framework.

\begin{table*}[t]
\centering
\caption{Detection and association results (\%) on the SeaRaV test set.}
\label{tab:benchmark_results}
\begingroup\small
\setlength{\tabcolsep}{3pt}\renewcommand{\arraystretch}{1.12}
\begin{tabular*}{\textwidth}{@{\extracolsep{\fill}}lccccc@{\hspace{12pt}}cccc@{\hspace{12pt}}c@{}}
\toprule
\multirow{2}{*}{Method} & \multicolumn{5}{c}{\textbf{Detection in PPI images}} & \multicolumn{4}{c}{\textbf{Detection in visible images}} & \multicolumn{1}{c}{\textbf{Association}} \\
\cmidrule(lr){2-6}\cmidrule(lr){7-10}\cmidrule(lr){11-11}
& $\mathrm{AP}_{0.5}\uparrow$ & $\mathrm{AP}_{75}\uparrow$ & $\mathrm{mAP}\uparrow$ & R@0.5$\uparrow$ & $P_D\uparrow$ & $\mathrm{AP}_{0.5}\uparrow$ & $\mathrm{AP}_{75}\uparrow$ & $\mathrm{mAP}\uparrow$ & R@0.5$\uparrow$ & $mAP_{\mathrm{rel}}\uparrow$ \\
\midrule
YOLO~\cite{jocher2024yolo11} & 62.33 & 50.99 & 43.83 & 85.14 & 44.90 & 53.98 & 30.18 & 30.40 & 65.66 & 30.89 \\
RT-DETR~\cite{zhao2024rtdetr} & 70.63 & 56.12 & 48.45 & 92.05 & 50.43 & 67.12 & 45.78 & 43.01 & 79.82 & \underline{42.24} \\
DINO~\cite{zhang2023dino} & 73.90 & 56.67 & 48.92 & \underline{93.86} & 54.78 & \underline{68.60} & \textbf{50.47} & \textbf{46.52} & 79.25 & 42.13 \\
DinoRADE~\cite{leitgeb2026dinorade} & 51.06 & 47.19 & 38.56 & 73.29 & 44.08 & \textendash{} & \textendash{} & \textendash{} & \textendash{} & \textendash{} \\
RaCFormer~\cite{chu2025racformer} & 60.07 & 57.14 & 49.59 & 77.89 & 54.63 & \textendash{} & \textendash{} & \textendash{} & \textendash{} & \textendash{} \\
RCBEVDet~\cite{lin2024rcbevdet} & \underline{76.07} & \underline{61.28} & \underline{57.12} & 87.86 & \underline{61.42} & \textendash{} & \textendash{} & \textendash{} & \textendash{} & \textendash{} \\
M$^2$D-LIF~\cite{zhao2025m2dlif} & 59.47 & 49.25 & 42.23 & 85.27 & 40.94 & \textendash{} & \textendash{} & \textendash{} & \textendash{} & \textendash{} \\
Achelous++~\cite{guan2026achelouspp} & \textendash{} & \textendash{} & \textendash{} & \textendash{} & \textendash{} & 66.42 & 43.12 & 39.79 & \underline{84.24} & \textendash{} \\
ASY-VRNet~\cite{guan2024asyvrnet} & \textendash{} & \textendash{} & \textendash{} & \textendash{} & \textendash{} & 54.55 & 41.18 & 36.76 & 68.32 & \textendash{} \\
\midrule
\textbf{Ours} & \textbf{89.18} & \textbf{75.38} & \textbf{64.89} & \textbf{96.00} & \textbf{82.21} & \textbf{78.32} & \underline{48.24} & \underline{46.01} & \textbf{88.37} & \textbf{75.11} \\
\bottomrule
\end{tabular*}

\vspace{2pt}
\begin{minipage}{\textwidth}
\footnotesize
\setlength{\parindent}{0pt}
\setlength{\parskip}{1pt}
\textbf{Note:} $\uparrow$ indicates higher is better. The best scores are bold, and the second-best scores are underlined. \textendash{} denotes an unavailable result.\par
\end{minipage}
\endgroup
\end{table*}

\subsection{Experimental Setup}
\label{sec:experimental_setup}
We train YOLO~\cite{jocher2024yolo11}, RT-DETR~\cite{zhao2024rtdetr}, and DINO~\cite{zhang2023dino} separately on PPI and visible images as single-modal baselines. To compare heterogeneous fusion strategies, we select representative millimeter-wave radar–vision methods from autonomous driving: DinoRADE~\cite{leitgeb2026dinorade}, RaCFormer~\cite{chu2025racformer}, and RCBEVDet~\cite{lin2024rcbevdet}. We include M$^2$D-LIF~\cite{zhao2025m2dlif}, designed for spatially aligned dual-modal images, to evaluate PPI–vision fusion without explicit geometric alignment. We also include Achelous++~\cite{guan2026achelouspp} and ASY-VRNet~\cite{guan2024asyvrnet} as representative millimeter-wave radar–vision methods for water-surface object detection. To the best of our knowledge, there is currently no public implementation that fuses PPI and visible images for vessel detection. We therefore adapt the inputs and geometric transformations for each method while retaining its core detection and fusion design. All methods use a single vessel class and horizontal bounding boxes. For each PPI image or camera view, we retain the 100 highest-scoring detections. Maritime radar detection must balance target detection and false-alarm control. Therefore, in addition to standard COCO $\mathrm{mAP}$ metrics~\cite{lin2014coco} and recall R@0.5, we report object-level detection probability $P_D$ for PPI detection when the mean number of false positives per scan is $\leq 0.5$. We also evaluate radar–vision association using $mAP_{\mathrm{rel}}$~\cite{OpenImages}. A predicted pair is correct if both boxes match the same unmatched ground-truth pair at $\mathrm{IoU}\geq 0.5$. For the single-modal baselines, we project PPI box centers into each camera view. We then match the projected points to visible-image box centers using the Hungarian algorithm.

\subsection{Benchmark Results on SeaRaV}
\label{sec:benchmark_results}
As shown in Table~\ref{tab:benchmark_results}, the approximately 40-point gap between R@0.5 and $P_D$ for the three single-modal methods suggests that true positives are not consistently ranked above false positives. Weak vessel responses may be difficult to distinguish from clutter using PPI features alone, so suppressing false alarms also removes many true detections. This difficulty also occurs in real marine radar PPI images, where sea clutter and interference can make vessel returns difficult to distinguish from non-target responses~\cite{chen2022marinefaster}. RCBEVDet and RaCFormer improve PPI $\mathrm{mAP}$ over the single-modal baselines, whereas M$^2$D-LIF does not when fusing unaligned PPI and visible images. Without geometric alignment, multimodal fusion may mix vessels with unrelated background, interfering with discriminative representation learning. Extending a fixed-size BEV or polar representation to a larger sensing area requires each grid cell or sampling unit to cover a larger physical area, potentially making weak vessel responses harder to distinguish from clutter. In contrast, our framework outperforms the baselines on all PPI metrics, improving $\mathrm{mAP}$ by 7.77 percentage points over RCBEVDet, the strongest baseline. The framework achieves a PPI $\mathrm{AP}_{75}$ of 75.38\%, indicating accurate vessel localization under a stricter IoU threshold. This advantage also persists under a strict false-alarm constraint, with $P_D$ 20.79 percentage points higher than that of the second-best method. The framework also has the smallest gap between R@0.5 and $P_D$, suggesting more reliable ranking of true detections above false positives. It also achieves the highest vision $\mathrm{AP}_{0.5}$ and recall. Our framework exceeds the best detect-then-associate baseline, which uses radar–camera calibration, by 32.9 points in $mAP_{\mathrm{rel}}$. SeaRaV's paired annotations enable direct evaluation of same-vessel detection pairs. Unlike separate detection labels, SeaRaV's object-level correspondences allow radar and visual annotations of the same vessel to supervise a shared query. This joint supervision helps the model learn more discriminative vessel representations from complementary observations.

\begin{figure}[t]
\centering
\includegraphics[width=\linewidth]{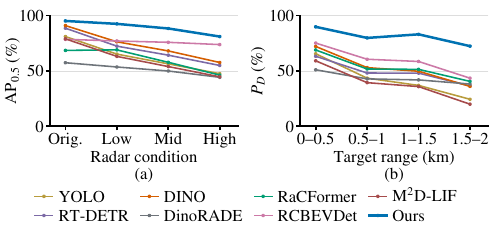}
\caption{PPI detection under radar degradation and across target ranges. (a) $\mathrm{AP}_{0.5}$ across radar conditions. (b) $P_D$ varies with target distance.}
\label{fig:robustness_range}
\end{figure}

Fig.~\ref{fig:robustness_range}(a) shows that $\mathrm{AP}_{0.5}$ generally decreases with increasing radar degradation. The proposed framework leads across all conditions and retains an $\mathrm{AP}_{0.5}$ of 80.98\% under the High condition, 7.25 percentage points above the strongest baseline. Because the radar variants share the same vessel instances and visible images, SeaRaV enables controlled comparisons of detection performance as radar observations degrade. The relative ranking of the baselines also changes across conditions, showing that performance on original observations alone does not capture robustness to radar degradation. As shown in Fig.~\ref{fig:robustness_range}(b), $P_D$ generally decreases with target distance. The framework's margin over the strongest baseline grows from 14.63 percentage points in the nearest range bin to 28.91 points in the farthest, where its $P_D$ remains 72.33\%. This higher far-range $P_D$ indicates fewer missed distant vessels under the same overall false-alarm budget. The framework retains $80.6\%$ of its nearest-bin $P_D$ in the farthest bin, versus RCBEVDet's $57.8\%$, indicating better performance retention across distances.

\subsection{Ablation Studies}
\label{sec:ablation_studies}
Table~\ref{tab:ablation_results} evaluates the contributions of visual fusion, geometric guidance, and object-level paired supervision to vessel detection and association. Radar-only removes the visual branch and vision supervision from the full model. Unguided fusion replaces geometry-guided visual sampling with query-learned sampling while retaining shared queries and object-level paired supervision. Independent queries retain geometric guidance but replace the shared-query vision head and paired supervision with a separate visual decoder and independent supervision for each modality. Unguided fusion has lower $\mathrm{mAP}$ and $P_D$ than Radar-only despite retaining paired supervision, consistent with Table~\ref{tab:benchmark_results}. This suggests that paired supervision alone does not ensure effective fusion without spatial alignment during visual feature retrieval. The full model improves $\mathrm{mAP}$ over Radar-only and increases $P_D$ by 30.6 percentage points, detecting more vessels under the same false-alarm constraint. With shared queries and paired supervision retained, geometry-guided fusion improves both PPI detection and association over Unguided fusion, increasing $mAP_{\mathrm{rel}}$ by 16.86 percentage points. Compared with independent queries, the full model improves $\mathrm{mAP}$ and $P_D$ by 3.3 and 4.4 percentage points, respectively, and $mAP_{\mathrm{rel}}$ by 14.9 percentage points. Both configurations use geometry and detection labels in both modalities, but only the full model uses vessel identities to link radar and visual supervision within a shared query. The concurrent gains in PPI detection and $mAP_{\mathrm{rel}}$ therefore support combining shared queries with SeaRaV's object-level paired supervision to learn vessel representations from complementary observations.

\begin{table}[t]
\centering
\caption{Ablation results on SeaRaV (\%).}
\label{tab:ablation_results}
\begingroup\small
\setlength{\tabcolsep}{1.5pt}\renewcommand{\arraystretch}{1.12}
\begin{tabular*}{\linewidth}{@{\extracolsep{\fill}}lcccccc@{}}
\toprule
Configuration & V & G & P & $\mathrm{mAP}\uparrow$ & $P_D\uparrow$ & $mAP_{\mathrm{rel}}\uparrow$ \\
\midrule
Radar-only & $\times$ & $\times$ & $\times$ & 47.50 & 51.62 & \textendash{} \\
Unguided fusion & $\checkmark$ & $\times$ & $\checkmark$ & 45.71 & 49.76 & 58.25 \\
Independent queries & $\checkmark$ & $\checkmark$ & $\times$ & \underline{61.58} & \underline{77.82} & \underline{60.24} \\
\midrule
\textbf{Full model} & $\checkmark$ & $\checkmark$ & $\checkmark$ & \textbf{64.89} & \textbf{82.21} & \textbf{75.11} \\
\bottomrule
\end{tabular*}

\vspace{2pt}
\begin{minipage}{\linewidth}
\footnotesize
\setlength{\parindent}{0pt}
\setlength{\parskip}{1pt}
\textbf{Note:} V, G, and P denote visual fusion, geometry guidance, and paired vision supervision, respectively.\par
\end{minipage}
\endgroup
\end{table}

\subsection{Real-World Adaptation}
\label{sec:real_world_adaptation}
As summarized in Table~\ref{tab:maritime_datasets}, existing marine radar–vision datasets provide limited object-level paired annotations. We evaluate SeaRaV pretraining by fine-tuning the model on WHUT-MSFVessel~\cite{huang2025whutmsfvessel} and Pohang Canal~\cite{chung2023pohang,choi2025polaris}. We manually establish cross-modal vessel correspondences using their existing radar and vision annotations. We allocate 160 frames for fine-tuning, 20 for validation, and 26 for testing on WHUT-MSFVessel. For Pohang Canal, the corresponding counts are 200, 30, and 40 frames. We use chronological splits within the selected acquisition sequences. For WHUT-MSFVessel, 20 buffer frames separate validation and testing, and the test segment follows a single vessel track. For Pohang Canal, we leave 10 buffer frames between training and validation and another 10 between validation and testing. Buffer frames are excluded from training and evaluation. All three initializations use the same splits, annotations, and fine-tuning settings, with checkpoints selected on the validation set. For each initialization, we fine-tune all model parameters for 2000 steps.

\begin{table}[t]
\centering
\caption{Real-data adaptation results (\%).}
\label{tab:real_adaptation}
\begingroup\small
\setlength{\tabcolsep}{2pt}\renewcommand{\arraystretch}{1.12}
\begin{tabular*}{\linewidth}{@{\extracolsep{\fill}}llccc@{}}
\toprule
Dataset & Pretraining & \shortstack{Radar\\$\mathrm{mAP}\uparrow$} & \shortstack{Vision\\$\mathrm{AP}_{0.5}\uparrow$} & \shortstack{Association\\$mAP_{\mathrm{rel}}\uparrow$} \\
\midrule
\multirow{3}{*}{\shortstack[l]{WHUT-\\MSFVessel}} & None & 55.62 & \underline{93.54} & \underline{92.31} \\
 & Original-only & \underline{74.84} & \textbf{100.00} & \textbf{100.00} \\
 & Noise-augmented & \textbf{80.84} & \textbf{100.00} & \textbf{100.00} \\
\midrule
\multirow{3}{*}{\shortstack[l]{Pohang\\Canal}} & None & 16.87 & 71.81 & 54.29 \\
 & Original-only & \underline{56.61} & \underline{77.35} & \underline{64.11} \\
 & Noise-augmented & \textbf{61.15} & \textbf{96.01} & \textbf{86.13} \\
\bottomrule
\end{tabular*}
\endgroup
\end{table}

Table~\ref{tab:real_adaptation} compares three initializations of our full framework. None denotes no SeaRaV pretraining. Original-only uses original radar observations with no simulated degradation, while Noise-augmented uses both original observations and their noise-degraded variants. Both use the same number of pretraining samples, with Original-only replacing each noise-degraded radar input with its original counterpart. Both SeaRaV-pretrained initializations improve radar $\mathrm{mAP}$, vision $\mathrm{AP}_{0.5}$, and $mAP_{\mathrm{rel}}$ on both real-world datasets. Compared with no SeaRaV pretraining, Noise-augmented pretraining increases radar $\mathrm{mAP}$ by 25.22 and 44.28 percentage points on WHUT-MSFVessel and Pohang Canal, respectively. It also improves radar $\mathrm{mAP}$ over Original-only pretraining on both datasets. For vision detection, Noise-augmented improves $\mathrm{AP}_{0.5}$ over Original-only by 18.66 percentage points on Pohang Canal, while both initializations achieve the same score on WHUT-MSFVessel. On Pohang Canal, Noise-augmented pretraining improves $mAP_{\mathrm{rel}}$ by 31.84 percentage points over no SeaRaV pretraining and by 22.02 points over Original-only. The gains over Original-only suggest that the observation-level degradation modeling in Sec.~\ref{sec:radar_noise_simulation} benefits real-world adaptation, extending its value beyond controlled robustness evaluation.

\section{Conclusion}
\label{sec:conclusion}
We introduce SeaRaV, a large-scale synthetic maritime radar–vision benchmark with object-level correspondences for wide-area vessel detection and association. The proposed geometry-guided radar-centric fusion framework uses shared queries with object-level paired supervision to predict corresponding vessel boxes in PPI and visible images. Experiments demonstrate improved detection and association, including PPI detection at long ranges and under radar degradation. SeaRaV pretraining improves real-world vessel detection, with additional gains from noise augmentation.
The supplementary material includes additional details on dataset construction, simulation settings, baseline implementation and adaptation, and evaluation protocols.

\section*{LLM Usage Statement}
OpenAI's ChatGPT and Codex were used to assist with manuscript language refinement, code optimization, figure and table refinement, and improvements to data processing and annotation workflows. The authors reviewed and verified all AI-assisted content and take full responsibility for the submitted work, including its scientific claims, reported results, and references.

{
    \small
    \bibliographystyle{ieeenat_fullname}
    \bibliography{main}

\begin{thebibliography}{31}
\providecommand{\natexlab}[1]{#1}
\providecommand{\url}[1]{\texttt{#1}}
\expandafter\ifx\csname urlstyle\endcsname\relax
  \providecommand{\doi}[1]{doi: #1}\else
  \providecommand{\doi}{doi: \begingroup \urlstyle{rm}\Url}\fi

\bibitem[Bialer and Haitman(2024)]{bialer2024radsimreal}
Oded Bialer and Yuval Haitman.
\newblock {RadSimReal}: Bridging the gap between synthetic and real data in
  radar object detection with simulation.
\newblock In \emph{Proceedings of the IEEE/CVF Conference on Computer Vision
  and Pattern Recognition (CVPR)}, pages 15407--15416, 2024.

\bibitem[Carion et~al.(2026)Carion, Gustafson, Hu, Debnath, Hu, {Suris
  Coll-Vinent}, Ryali, Alwala, Khedr, Huang, Lei, Ma, Guo, Kalla, Marks, Greer,
  Wang, Sun, R{\"a}dle, Afouras, Mavroudi, Xu, Wu, Zhou, Momeni, Hazra, Ding,
  Vaze, Porcher, Li, Li, Kamath, Cheng, Doll{\'a}r, Ravi, Saenko, Zhang, and
  Feichtenhofer]{carion2025sam3}
Nicolas Carion, Laura Gustafson, Yuan-Ting Hu, Shoubhik Debnath, Ronghang Hu,
  Didac {Suris Coll-Vinent}, Chaitanya Ryali, Kalyan~Vasudev Alwala, Haitham
  Khedr, Andrew Huang, Jie Lei, Tengyu Ma, Baishan Guo, Arpit Kalla, Markus
  Marks, Joseph Greer, Meng Wang, Peize Sun, Roman R{\"a}dle, Triantafyllos
  Afouras, Effrosyni Mavroudi, Katherine Xu, Tsung-Han Wu, Yu Zhou, Liliane
  Momeni, Rishi Hazra, Shuangrui Ding, Sagar Vaze, Francois Porcher, Feng Li,
  Siyuan Li, Aishwarya Kamath, Ho~Kei Cheng, Piotr Doll{\'a}r, Nikhila Ravi,
  Kate Saenko, Pengchuan Zhang, and Christoph Feichtenhofer.
\newblock {SAM 3}: Segment anything with concepts.
\newblock In \emph{International Conference on Learning Representations
  (ICLR)}, 2026.

\bibitem[Chen et~al.(2022)Chen, Mu, Guan, Liu, and Zhou]{chen2022marinefaster}
Xiaolong Chen, Xiaoqian Mu, Jian Guan, Ningbo Liu, and Wei Zhou.
\newblock Marine target detection based on {Marine-Faster R-CNN} for navigation
  radar plane position indicator images.
\newblock \emph{Frontiers of Information Technology \& Electronic Engineering},
  23\penalty0 (4):\penalty0 630--643, 2022.

\bibitem[Choi et~al.(2025)Choi, Cho, Lee, Kim, Yang, Kim, and
  Cho]{choi2025polaris}
Jiwon Choi, Dongjin Cho, Gihyeon Lee, Hogyun Kim, Geonmo Yang, Joowan Kim, and
  Younggun Cho.
\newblock {PoLaRIS} dataset: A maritime object detection and tracking dataset
  in {Pohang Canal}.
\newblock In \emph{Proceedings of the IEEE International Conference on Robotics
  and Automation (ICRA)}, pages 13626--13632, 2025.

\bibitem[Chu et~al.(2025)Chu, Deng, You, Duan, Li, and Zhang]{chu2025racformer}
Xiaomeng Chu, Jiajun Deng, Guoliang You, Yifan Duan, Houqiang Li, and Yanyong
  Zhang.
\newblock {RaCFormer}: Towards high-quality {3D} object detection via
  query-based radar-camera fusion.
\newblock In \emph{Proceedings of the IEEE/CVF Conference on Computer Vision
  and Pattern Recognition (CVPR)}, pages 17081--17091, 2025.

\bibitem[Chung et~al.(2023)Chung, Kim, Lee, and Kim]{chung2023pohang}
Dongha Chung, Jonghwi Kim, Changyu Lee, and Jinwhan Kim.
\newblock {Pohang Canal} dataset: A multimodal maritime dataset for autonomous
  navigation in restricted waters.
\newblock \emph{The International Journal of Robotics Research}, 42\penalty0
  (12):\penalty0 1104--1114, 2023.

\bibitem[DeFilippo et~al.(2021)DeFilippo, Sacarny, and
  Robinette]{defilippo2021robowhaler}
Michael DeFilippo, Michael Sacarny, and Paul Robinette.
\newblock {RoboWhaler}: A robotic vessel for marine autonomy and dataset
  collection.
\newblock In \emph{OCEANS 2021: San Diego--Porto}, pages 1--7, 2021.

\bibitem[Guan et~al.(2024)Guan, Yao, Man, Zhu, Yue, Smith, Lim, and
  Yue]{guan2024asyvrnet}
Runwei Guan, Shanliang Yao, Ka~Lok Man, Xiaohui Zhu, Yong Yue, Jeremy~S. Smith,
  Eng~Gee Lim, and Yutao Yue.
\newblock {ASY-VRNet}: Waterway panoptic driving perception model based on
  asymmetric fair fusion of vision and {4D} {mmWave} radar.
\newblock In \emph{Proceedings of the IEEE/RSJ International Conference on
  Intelligent Robots and Systems (IROS)}, pages 12479--12486, 2024.

\bibitem[Guan et~al.(2026)Guan, Zhao, Yao, Yu, Zhu, Liu, Lim, Ding, Yue, and
  Xiong]{guan2026achelouspp}
Runwei Guan, Haocheng Zhao, Shanliang Yao, Limin Yu, Xiaohui Zhu, Ryan~Wen Liu,
  Eng~Gee Lim, Weiping Ding, Yutao Yue, and Hui Xiong.
\newblock {Achelous++}: Power-oriented multi-task panoptic waterway perception
  framework based on vision-radar fusion.
\newblock \emph{Applied Soft Computing}, 192:\penalty0 114787, 2026.

\bibitem[Huang et~al.(2025)Huang, Feng, Xu, Liu, He, Gan, Wang, and
  Wang]{huang2025whutmsfvessel}
Wenbin Huang, Hui Feng, Haixiang Xu, Xu Liu, Jianhua He, Langxiong Gan,
  Xiaoqian Wang, and Shanshan Wang.
\newblock Surface vessels detection and tracking method and datasets with
  multi-source data fusion in real-world complex scenarios.
\newblock \emph{Sensors}, 25\penalty0 (7):\penalty0 2179, 2025.

\bibitem[Jang et~al.(2026)Jang, Yang, Kim, Lee, Kim, Park, Jeon, Koh, Kang,
  Jung, Jung, and Kim]{jang2026moana}
Hyesu Jang, Wooseong Yang, Hanguen Kim, Dongje Lee, Yongjin Kim, Jinbum Park,
  Minsoo Jeon, Jaeseong Koh, Yejin Kang, Minwoo Jung, Sangwoo Jung, and Ayoung
  Kim.
\newblock {MOANA}: Multi-radar dataset for maritime odometry and autonomous
  navigation application.
\newblock \emph{The International Journal of Robotics Research}, 45\penalty0
  (2):\penalty0 193--203, 2026.

\bibitem[Jeong et~al.(2024)Jeong, Chadda, and {Quattrini
  Li}]{jeong2024activeavoidance}
Mingi Jeong, Arihant Chadda, and Alberto {Quattrini Li}.
\newblock Active learning-augmented intention-aware obstacle avoidance of
  autonomous surface vehicles in high-traffic waters.
\newblock In \emph{Proceedings of the IEEE/RSJ International Conference on
  Intelligent Robots and Systems (IROS)}, pages 10005--10012, 2024.

\bibitem[Jocher and Qiu(2024)]{jocher2024yolo11}
Glenn Jocher and Jing Qiu.
\newblock Ultralytics {YOLO11}.
\newblock Software, 2024.
\newblock \url{https://github.com/ultralytics/ultralytics}.

\bibitem[Kuznetsova et~al.(2020)Kuznetsova, Rom, Alldrin, Uijlings, Krasin,
  Pont-Tuset, Kamali, Popov, Malloci, Kolesnikov, Duerig, and
  Ferrari]{OpenImages}
Alina Kuznetsova, Hassan Rom, Neil Alldrin, Jasper Uijlings, Ivan Krasin, Jordi
  Pont-Tuset, Shahab Kamali, Stefan Popov, Matteo Malloci, Alexander
  Kolesnikov, Tom Duerig, and Vittorio Ferrari.
\newblock {The Open Images Dataset V4}: Unified image classification, object
  detection, and visual relationship detection at scale.
\newblock \emph{International Journal of Computer Vision}, 128\penalty0
  (7):\penalty0 1956--1981, 2020.

\bibitem[Leitgeb et~al.(2026)Leitgeb, Puchleitner, Ronecker, and
  Watzenig]{leitgeb2026dinorade}
Christof Leitgeb, Thomas Puchleitner, Max~Peter Ronecker, and Daniel Watzenig.
\newblock {DinoRADE}: Full spectral radar-camera fusion with vision foundation
  model features for multi-class object detection in adverse weather.
\newblock In \emph{Proceedings of the IEEE/CVF Conference on Computer Vision
  and Pattern Recognition (CVPR) Workshops}, pages 737--746, 2026.

\bibitem[Li et~al.(2026)Li, Ye, Tang, Zhang, Zuo, Huang, Li, Meng, and
  Gao]{li2026mmusvsim}
Ziao Li, Jianxiong Ye, Biao Tang, Leping Zhang, Kun Zuo, Siyu Huang, Mengtang
  Li, Deyu Meng, and Chenqiang Gao.
\newblock {MMUSV-Sim}: A maritime simulation platform for multi-{USV}
  cooperative perception.
\newblock \emph{arXiv preprint arXiv:2608.14207v2}, 2026.

\bibitem[Lin et~al.(2014)Lin, Maire, Belongie, Hays, Perona, Ramanan,
  Doll{\'a}r, and Zitnick]{lin2014coco}
Tsung-Yi Lin, Michael Maire, Serge Belongie, James Hays, Pietro Perona, Deva
  Ramanan, Piotr Doll{\'a}r, and C.~Lawrence Zitnick.
\newblock {Microsoft COCO}: Common objects in context.
\newblock In \emph{Proceedings of the European Conference on Computer Vision
  (ECCV)}, pages 740--755. Springer, 2014.

\bibitem[Lin et~al.(2024)Lin, Liu, Xia, Wang, Wang, Qi, Dong, Dong, Zhang, and
  Zhu]{lin2024rcbevdet}
Zhiwei Lin, Zhe Liu, Zhongyu Xia, Xinhao Wang, Yongtao Wang, Shengxiang Qi,
  Yang Dong, Nan Dong, Le Zhang, and Ce Zhu.
\newblock {RCBEVDet}: Radar-camera fusion in bird's eye view for {3D} object
  detection.
\newblock In \emph{Proceedings of the IEEE/CVF Conference on Computer Vision
  and Pattern Recognition (CVPR)}, pages 14928--14937, 2024.

\bibitem[Lisowski and Szklarski(2022)]{lisowski2022quality}
J{\'o}zef Lisowski and Andrzej Szklarski.
\newblock Quality analysis of small maritime target detection by means of
  passive radar reflectors in different sea states.
\newblock \emph{Remote Sensing}, 14\penalty0 (24):\penalty0 6342, 2022.

\bibitem[Mock et~al.(2025)Mock, Magnusson, and Hertzberg]{mock2025radarays}
Alexander Mock, Martin Magnusson, and Joachim Hertzberg.
\newblock {RadaRays}: Real-time simulation of rotating {FMCW} radar for mobile
  robotics via hardware-accelerated ray tracing.
\newblock \emph{IEEE Robotics and Automation Letters}, 10\penalty0
  (3):\penalty0 2470--2477, 2025.

\bibitem[Song et~al.(2025)Song, Wu, Wu, Song, Xu, and Zhang]{song2025ravideep}
Yuying Song, Jingxuan Wu, Wei Wu, Chunyi Song, Zhiwei Xu, and Ming Zhang.
\newblock {RaViDeep}: Target detection based on deep fusion of radar and vision
  in berthing scenarios.
\newblock \emph{IEEE Transactions on Intelligent Vehicles}, 10\penalty0
  (3):\penalty0 1714--1731, 2025.

\bibitem[Vivone et~al.(2017)Vivone, Braca, Granstr{\"o}m, Natale, and
  Chanussot]{vivone2017converted}
Gemine Vivone, Paolo Braca, Karl Granstr{\"o}m, Antonio Natale, and Jocelyn
  Chanussot.
\newblock Converted measurements {Bayesian} extended target tracking applied to
  {X}-band marine radar data.
\newblock \emph{Journal of Advances in Information Fusion}, 12\penalty0
  (2):\penalty0 189--210, 2017.

\bibitem[Watts and Rosenberg(2022)]{watts2022challenges}
Simon Watts and Luke Rosenberg.
\newblock Challenges in radar sea clutter modelling.
\newblock \emph{IET Radar, Sonar \& Navigation}, 16\penalty0 (9):\penalty0
  1403--1414, 2022.

\bibitem[Xu et~al.(2025{\natexlab{a}})Xu, Chen, Shang, Ma, Wu, Lin, Zhan, and
  Shi]{xu2025mmships}
Fan Xu, Chuibin Chen, Zhigao Shang, Kai-Kuang Ma, Qihui Wu, Zebin Lin, Jie
  Zhan, and Yizhou Shi.
\newblock Deep multi-modal ship detection and classification network.
\newblock \emph{IEEE Transactions on Circuits and Systems for Video
  Technology}, 35\penalty0 (5):\penalty0 4256--4270, 2025{\natexlab{a}}.

\bibitem[Xu et~al.(2025{\natexlab{b}})Xu, Yu, He, Pang, and
  Zhang]{xu2025multistage}
Hu Xu, Yang Yu, Ju He, Changsong Pang, and Xiaomin Zhang.
\newblock Multistage fusion object detection with marine radar and camera in
  complex maritime context.
\newblock \emph{IEEE Transactions on Instrumentation and Measurement},
  74:\penalty0 1--14, 2025{\natexlab{b}}.
\newblock Article 2532414.

\bibitem[Yao et~al.(2025)Yao, Guan, Ni, Xu, Yue, Zhu, and Liu]{yao2025usvtrack}
Shanliang Yao, Runwei Guan, Yi Ni, Sen Xu, Yong Yue, Xiaohui Zhu, and Ryan~Wen
  Liu.
\newblock {USVTrack}: {USV}-based {4D} radar-camera tracking dataset for
  autonomous driving in inland waterways.
\newblock In \emph{Proceedings of the IEEE/RSJ International Conference on
  Intelligent Robots and Systems (IROS)}, pages 19016--19023, 2025.

\bibitem[Ying et~al.(2025)Ying, Xiao, An, Li, He, Li, Cao, Li, Wang, Hu, Xu,
  Lin, Li, Zhou, Liu, and Sheng]{ying2025rgbttiny}
Xinyi Ying, Chao Xiao, Wei An, Ruojing Li, Xu He, Boyang Li, Xu Cao, Zhaoxu Li,
  Yingqian Wang, Mingyuan Hu, Qingyu Xu, Zaiping Lin, Miao Li, Shilin Zhou, Li
  Liu, and Weidong Sheng.
\newblock Visible-thermal tiny object detection: A benchmark dataset and
  baselines.
\newblock \emph{IEEE Transactions on Pattern Analysis and Machine
  Intelligence}, 47\penalty0 (7):\penalty0 6088--6096, 2025.

\bibitem[Zhang et~al.(2023)Zhang, Li, Liu, Zhang, Su, Zhu, Ni, and
  Shum]{zhang2023dino}
Hao Zhang, Feng Li, Shilong Liu, Lei Zhang, Hang Su, Jun Zhu, Lionel~M. Ni, and
  Heung-Yeung Shum.
\newblock {DINO}: {DETR} with improved {DeNoising} anchor boxes for end-to-end
  object detection.
\newblock In \emph{International Conference on Learning Representations
  (ICLR)}, 2023.

\bibitem[Zhao et~al.(2025)Zhao, Liu, Gao, Sun, Yuan, and Wei]{zhao2025m2dlif}
Tianyi Zhao, Boyang Liu, Yanglei Gao, Yiming Sun, Maoxun Yuan, and Xingxing
  Wei.
\newblock Rethinking multi-modal object detection from the perspective of
  mono-modality feature learning.
\newblock In \emph{Proceedings of the IEEE/CVF International Conference on
  Computer Vision (ICCV)}, pages 6364--6373, 2025.

\bibitem[Zhao et~al.(2024)Zhao, Lv, Xu, Wei, Wang, Dang, Liu, and
  Chen]{zhao2024rtdetr}
Yian Zhao, Wenyu Lv, Shangliang Xu, Jinman Wei, Guanzhong Wang, Qingqing Dang,
  Yi Liu, and Jie Chen.
\newblock {DETRs} beat {YOLOs} on real-time object detection.
\newblock In \emph{Proceedings of the IEEE/CVF Conference on Computer Vision
  and Pattern Recognition (CVPR)}, pages 16965--16974, 2024.

\bibitem[Zhu et~al.(2021)Zhu, Su, Lu, Li, Wang, and Dai]{zhu2021deformable}
Xizhou Zhu, Weijie Su, Lewei Lu, Bin Li, Xiaogang Wang, and Jifeng Dai.
\newblock Deformable {DETR}: Deformable transformers for end-to-end object
  detection.
\newblock In \emph{International Conference on Learning Representations
  (ICLR)}, 2021.

\end{thebibliography}
}
\end{document}